\RequirePackage{fix-cm}
\documentclass[a4paper,10pt]{article}
\usepackage[T1]{fontenc}
\usepackage{helvet}

\usepackage{amsmath,amssymb,graphicx,array,booktabs}
\usepackage[a4paper,margin=25.4mm,headheight=12pt,headsep=12pt,footskip=25pt]{geometry}
\usepackage{caption,ragged2e}
\IfFileExists{placeins.sty}{\usepackage{placeins}}{\newcommand{\FloatBarrier}{\clearpage}}
\IfFileExists{needspace.sty}{\usepackage{needspace}}{\newcommand{\Needspace}[1]{}}
\usepackage[numbers,square,sort&compress]{natbib}
\usepackage[hidelinks,bookmarks=false]{hyperref}
\ifdefined\pdfminorversion\pdfminorversion=7\relax\fi
\hypersetup{pdftitle={Leveraging Pixel-Space Future Prediction for Saliency-Guided Visual Reinforcement Learning},
  pdfauthor={Yoshiki Kato, Koma Torii, Yuji Yamauchi}}

\newcommand{\FIG}[2]{#1\par#2\par}
\newcommand{\secsize}{\normalfont\fontsize{12bp}{14bp}\selectfont\bfseries\raggedright}
\newcommand{\subsecsize}{\normalfont\fontsize{10bp}{12bp}\selectfont\bfseries\raggedright}
\newcommand{\subsubsecsize}{\normalfont\fontsize{10bp}{12bp}\selectfont\itshape\raggedright}
\newenvironment{keywords}
  {\par\addvspace{12bp}\begingroup\parskip=0pt
   \noindent{\fontsize{11bp}{13bp}\selectfont\bfseries Keywords\par}%
   \nobreak\vspace{6bp}\noindent\fontsize{9.4bp}{12bp}\selectfont\bfseries\RaggedRight}
  {\par\endgroup\addvspace{12bp}}
\renewenvironment{abstract}
  {\par\addvspace{12bp}\begingroup\parskip=0pt
   \noindent{\fontsize{11bp}{13bp}\selectfont\bfseries Abstract\par}%
   \nobreak\vspace{6bp}\noindent}
  {\par\endgroup\addvspace{12bp}}
\newcommand\ACRTauthorinfo[1]{\par\begingroup\parskip=0pt\fontsize{10bp}{12bp}\selectfont\noindent #1\par\endgroup\addvspace{12bp}}
\providecommand{\bibcommenthead}{}
\makeatletter
\renewcommand\normalsize{%
  \@setfontsize\normalsize{10bp}{12bp}%
  \abovedisplayskip 6bp plus 1bp minus 2bp
  \belowdisplayskip 6bp plus 1bp minus 2bp
  \abovedisplayshortskip 6bp plus 1bp minus 2bp
  \belowdisplayshortskip 6bp plus 1bp minus 2bp
  \let\@listi\@listI}
\renewcommand\small{\@setfontsize\small{9bp}{12bp}}
\normalsize
\renewcommand\section{\def\@seccntformat##1{{\csname the##1\endcsname.\nobreakspace}}%
  \@startsection{section}{1}{\z@}{10bp plus 2pt}{7bp}{\secsize}}
\renewcommand\subsection{\def\@seccntformat##1{{\csname the##1\endcsname\nobreakspace}}%
  \@startsection{subsection}{2}{\z@}{10bp plus 2pt}{6bp}{\subsecsize}}
\renewcommand\subsubsection{\def\@seccntformat##1{{\csname the##1\endcsname\nobreakspace}}%
  \@startsection{subsubsection}{3}{\z@}{10bp plus 2pt}{6bp}{\subsubsecsize}}
\renewcommand{\maketitle}{%
  \begingroup\parindent=0pt\parskip=0pt
  {\hyphenpenalty=10000\exhyphenpenalty=10000
   \fontsize{16bp}{19bp}\selectfont\bfseries\raggedright\@title\par}%
  \vspace{10bp}%
  {\fontsize{10bp}{12bp}\selectfont\bfseries\@author\par}%
  \endgroup\vspace{4bp}}

\makeatother
\AtBeginDocument{%
  
  \pagestyle{plain}\justifying\raggedbottom
  \setlength{\parindent}{1em}\setlength{\parskip}{1.5bp plus 0.5bp minus 0.5bp}%
  \setlength{\intextsep}{9bp plus 2bp minus 1bp}%
  \setlength{\textfloatsep}{10bp plus 2bp minus 1bp}%
  \setlength{\emergencystretch}{2em}%
  \clubpenalty=5000\widowpenalty=5000\displaywidowpenalty=5000
  \normalsize
  \setlength{\abovedisplayskip}{6bp plus 1bp minus 2bp}%
  \setlength{\belowdisplayskip}{6bp plus 1bp minus 2bp}%
}

\title{Leveraging Pixel-Space Future Prediction for Saliency-Guided Visual Reinforcement Learning}
\author{Yoshiki Kato\textsuperscript{1}, Koma Torii\textsuperscript{1}, Yuji Yamauchi\textsuperscript{1*}}
\date{}
\begin{document}
\maketitle
\ACRTauthorinfo{%
\textsuperscript{1}\enspace Department of Artificial Intelligence and Robotics, Chubu University,\par
\hspace*{1em}1200 Matsumoto-cho, Kasugai-shi, Aichi 487-8501, Japan\par
\textsuperscript{*}\enspace corresponding author. E-mail: \href{mailto:yuu@fsc.chubu.ac.jp}{\nolinkurl{yuu@fsc.chubu.ac.jp}}}

\begin{abstract}
In visual reinforcement learning, a critic can learn to evaluate the current action using value estimates from predicted images.
Background features unrelated to the task can influence these estimates.
To reduce this sensitivity, we apply saliency guidance to both observed and predicted images.
We use DeepLIFT to estimate each pixel's contribution to the action value ($Q$-value) and form binary masks by thresholding the scores and applying morphological closing.
During training, we penalize changes in $Q$-values when pixels outside the masks are replaced.
Mask prediction serves as an auxiliary task for the shared encoder.
The trained policy selects actions directly from observations without predicting future frames or computing saliency maps.
We trained policies with standard backgrounds and evaluated them with video backgrounds.
At 50,000 steps, we compared mean returns across three runs per condition, one per training seed.
With prediction horizons of two and four frames, our method achieved higher mean returns than Saliency-Guided Q-Networks (SGQN) on all three continuous control tasks.
Of the three horizons tested, two frames yielded the highest mean on each task. With nine frames, mean returns fell below those of SGQN on two tasks.
On Cartpole Balance with two predicted frames, mean returns were 795.6 with saliency guidance and 226.7 without it.
\end{abstract}
\begin{keywords}
visual reinforcement learning, future prediction, saliency guidance, action value, visual~distractions
\end{keywords}

\section{Introduction}
\label{Introduction}

To balance a pole on a cart, a vision-based agent must track the cart's position and the pole's angle. A change in the background alone should not affect which action the agent chooses. In visual reinforcement learning, however, agents that learn policies from images~\cite{mnihHumanlevelControlDeep2015,levineEndtoendTrainingDeep2016} may need extensive experience to identify features useful for control~\cite{denisImprovingSampleEfficiency2021,laskinCURLContrastiveUnsupervised2020}. Performance can also decline when the background differs from the one seen during training~\cite{cobbeQuantifyingGeneralizationReinforcement2019,stoneDistractingControlSuite2021}.

One way to make use of limited experience is to predict future states and incorporate them into learning. Some methods predict states in a latent space~\cite{haWorldModels2018,hafnerLearningLatentDynamics2019,hafnerDreamControlLearning2020}, while others generate images of future observations~\cite{kaiserModelBasedReinforcementLearning2020,alonsoDiffusionWorldModeling2024}. In our earlier work~\cite{kato2025}, we combined the value of the observed next state with values estimated from subsequent predicted images to construct the learning target for the current action. We call this approach predictive value learning.

Consider two predicted images that differ only in the background. The cart is in the same position and the pole is at the same angle in both images. If the background pattern affects the estimated value, the two predictions can lead to different assessments of the same action.

Bertoin et al.~\cite{bertoinLookWhereYou2022} proposed Saliency-Guided Q-Networks (SGQN). SGQN uses each pixel's contribution to the estimated action value ($Q$-value) to construct a saliency mask that identifies which regions of an observed image to retain. To discourage reliance on pixels outside the mask, SGQN penalizes changes in $Q$-values after masking. Predicting future frames in pixel space lets us associate each attribution with a pixel location in the predicted image. We use this correspondence to apply saliency guidance at every predicted time step.

\begin{figure}[!htb]
\centering
\FIG{\includegraphics[width=0.87\linewidth]{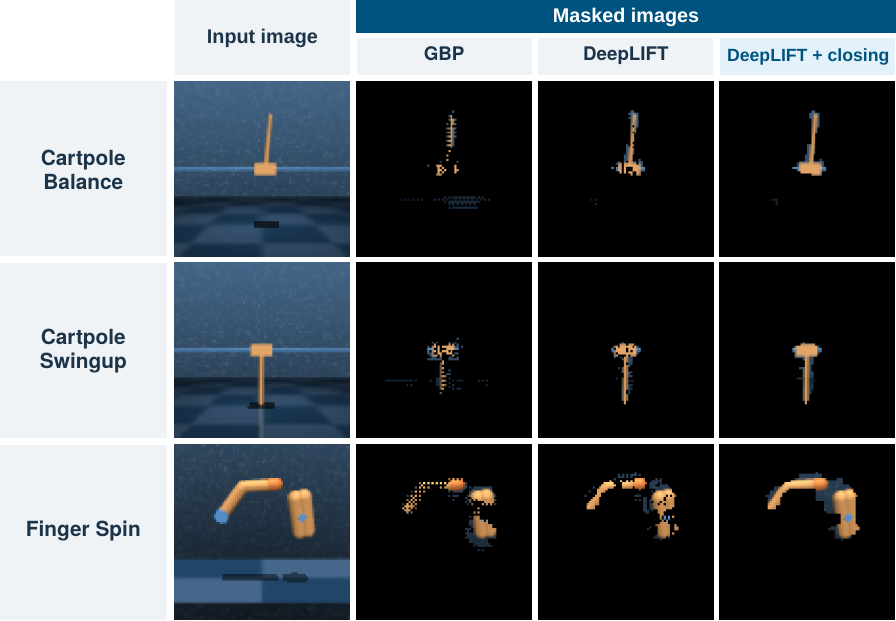}}
{\caption{Regions retained by different saliency masks. From left to right, the columns show the input image and the regions retained by GBP, DeepLIFT, and DeepLIFT with morphological closing of the binary mask. Masked regions appear in black for visualization.}
\label{fig:saliency_mask_gbp_dpl3}}
\end{figure}
\FloatBarrier

A mask that hides part of the controlled object can remove cues needed for value estimation. In Figure~\ref{fig:saliency_mask_gbp_dpl3}, the masks obtained with Guided Backpropagation (GBP)~\cite{springenbergStrivingSimplicityAll2015a}, the attribution method used in SGQN, leave gaps along the pole and the finger. We therefore use DeepLIFT~\cite{shrikumarLearningImportantFeatures2017} to estimate attributions relative to a reference image and apply morphological closing to fill small gaps in the binary mask.

We incorporate two forms of saliency guidance into predictive value learning. We regularize $Q$-values for both observed and predicted images and use mask prediction as an auxiliary task to train the encoder. To assess their combined contribution, we compare predictive value learning with and without saliency guidance on Cartpole Balance at a fixed horizon of two frames. We also compare our method with SGQN under dynamic backgrounds and examine how performance varies with the prediction horizon. Finally, we inspect the images to distinguish information lost during prediction from information lost during masking.

\section{Related work}
\label{Relatedworks}
\subsection{Future prediction in visual reinforcement learning}

The World Models framework~\cite{haWorldModels2018} represents environment dynamics in a latent space that compresses visual observations. PlaNet~\cite{hafnerLearningLatentDynamics2019} uses predicted latent states to plan actions. Dreamer~\cite{hafnerDreamControlLearning2020,hafnerMasteringDiverseControl2025} learns a policy from sequences of latent states generated by a world model.

Other world models generate images. SimPLe~\cite{kaiserModelBasedReinforcementLearning2020} uses a video prediction model to build a simulated environment in which it trains a policy. IRIS~\cite{micheliTransformersAreSampleEfficient2022a} encodes images as discrete tokens and predicts future token sequences with a Transformer. DIAMOND~\cite{alonsoDiffusionWorldModeling2024} uses a diffusion model to generate observations, with particular attention to visual details relevant to control.

In our earlier work~\cite{kato2025}, we predicted several frames beyond each transition observed in the environment. The values estimated from those frames contributed to the learning target for the $Q$-value of the action taken. Here we build on this approach and regularize the critic to reduce its sensitivity to pixels outside the saliency mask in each predicted image.

\subsection{Visual distractions and saliency guidance}

To learn representations that are robust to changes in background and appearance, RAD~\cite{laskinReinforcementLearningAugmented2020} uses data augmentation and CURL~\cite{laskinCURLContrastiveUnsupervised2020} uses contrastive learning. SODA~\cite{hansenGeneralizationReinforcementLearning2021} separates representation learning on augmented images from policy learning to promote generalization across changes in appearance.

Methods differ in how they select image regions and use that information during training. SGQN~\cite{bertoinLookWhereYou2022} uses saliency masks to regularize $Q$-values and predicts the masks as an auxiliary task. SGFD~\cite{changLearningGeneralizableAgents2023} weights samples according to saliency and reduces correlations between features. MaDi~\cite{grootenMaDiLearningMask2024a} learns masks from rewards and applies them to the inputs of the policy and value function.

A predictive model can devote part of its capacity to reproducing the background. Policy-Shaped Prediction~\cite{hutsonPolicyShapedPrediction2024} uses segmentation and a weighted reconstruction loss to prioritize information relevant to the policy when training the world model. In our approach, we freeze the pretrained image predictor and apply saliency guidance when the value function processes the generated images.

\subsection{Pixel attribution and mask refinement}

GBP~\cite{springenbergStrivingSimplicityAll2015a} controls the flow of gradients during backpropagation to visualize regions associated with a model's output. Grad-CAM~\cite{selvaraju2017grad} uses feature maps from a convolutional layer and their gradients for this purpose. Gradient computation can introduce grid patterns~\cite{odenaDeconvolutionCheckerboardArtifacts2016}. SmoothGrad~\cite{smilkovSmoothGradRemovingNoise2017} reduces noise by averaging gradients over several slightly perturbed versions of an input.

Integrated Gradients~\cite{sundararajanAxiomaticAttributionDeep2017} integrates gradients along a path from a reference input to the input of interest. DeepLIFT~\cite{shrikumarLearningImportantFeatures2017} uses differences in activation between the two inputs to estimate how much each input feature contributes to the change in the model's output. Since the number of inputs we process grows with the prediction horizon, we use DeepLIFT to avoid evaluating gradients at multiple points along the path.

Thresholding pixel attributions can leave small holes in the selected regions. We use morphological closing~\cite{gonzalezDigitalImageProcessing2018} to fill these holes. The shape of a mask alone cannot establish how faithfully the selected regions reflect the basis of a model's decision~\cite{adebayoSanityChecksSaliency2018}. We therefore examine which regions the masks retain and separately compare control performance using evaluation returns.

\section{Value learning with pixel-space prediction}
\label{PixelSpacePredictiveReinforcementLearning}

Our method builds on predictive value learning~\cite{kato2025}. We first describe the learning target based on the observed next state and then show how to incorporate values estimated from images predicted beyond that state.

\subsection{Learning action values with SAC+AE}

For continuous control, we use SAC+AE, which augments Soft Actor-Critic (SAC)~\cite{haarnojaSoftActorCriticOffPolicy2018} with an auxiliary image reconstruction task~\cite{denisImprovingSampleEfficiency2021}. SAC balances reward and exploration by accounting for both expected return and policy entropy. The actor, which represents the policy, and the critic, which estimates action values, share the convolutional layers of the image encoder. The reconstruction loss updates the critic's encoder and the decoder. We block gradients from the actor loss at the shared convolutional layers.

The observation $s_t$ at time $t$ is an $84\times84\times9$ tensor formed by stacking the three most recent RGB frames along the channel dimension. We refer to this visual observation as the state. Let $a_t$ denote the action taken at time $t$, $r_t$ the resulting reward, and $\gamma$ the discount factor. The learning target based on the observed next state $s_{t+1}$ is
\begin{equation}
 y_t=r_t+\gamma c_t\bar V(s_{t+1})
 \label{eq:target_value}
\end{equation}
The continuation flag $c_t$ is zero when the environment reaches a terminal state and one otherwise. When a time limit truncates an episode, we set $c_t=1$ to retain the next state's value.

The critic has two $Q$-networks, $Q_{\theta_1}$ and $Q_{\theta_2}$, with corresponding target networks $\bar Q_1$ and $\bar Q_2$. For policy $\pi$, we define the soft state value as
\begin{equation}
 \bar V(s)=
 \mathbb{E}_{a\sim\pi(\cdot\mid s)}
 \left[\min_{i\in\{1,2\}}\bar Q_i(s,a)-\alpha\log\pi(a\mid s)\right]
 \label{eq:soft_value}
\end{equation}
The temperature parameter $\alpha$ controls the weight of the entropy term. The actor update uses the smaller of the two $Q$-values from the online networks.

For transitions sampled from the replay buffer $\mathcal D$, we train both networks to match the same target by minimizing the sum of squared errors
\begin{equation}
 \mathcal L_{\mathrm{SAC}}=
 \mathbb E_{\mathcal D}\left[\sum_{i=1}^{2}
 \bigl(Q_{\theta_i}(s_t,a_t)-y_t\bigr)^2\right]
 \label{eq:sac_loss}
\end{equation}
We stop gradients through the target computation. Every two training steps, we apply a soft update to the target networks, mixing in the online parameters with coefficients of 0.01 for the $Q$-networks and 0.05 for the encoder.

\subsection{Predicting future frames}
\label{sec:pixel_space_future_prediction}

We use Convolutional Dynamic Neural Advection (CDNA)~\cite{finnUnsupervisedLearningPhysical2016} to predict the next frame. Given a history of images and actions, CDNA estimates a set of convolution kernels that describe pixel motion and a set of masks for combining the transformed images. It applies each kernel to the image and blends the results according to the masks. We pretrain CDNA on data collected with SGQN by minimizing the discrepancy between predicted and observed images. We keep the predictor parameters $\phi$ fixed during reinforcement learning.

Before generating a prediction sequence, we initialize the internal state of the ConvLSTM to zero and update it by feeding in the six preceding observed frames and their corresponding actions in order. We exclude samples in which the transition of interest or its history includes the end of an episode. This keeps frames from different episodes out of the same sequence.

Prediction starts from the next observation $s_{t+1}$ obtained after executing $a_t$. Let $\tilde s_k$ denote the input available at time $k$, $h_k$ the internal state, and $\mu_\pi(\tilde s_k)$ the deterministic mean action of the actor. The function $F_\phi$ generates a new frame, stacks it with the two preceding frames, and updates the internal state.
\begin{equation}
 (\hat s_{k+1},h_{k+1})=
 F_\phi\bigl(\tilde s_k,\mu_\pi(\tilde s_k),h_k\bigr)
 \label{eq:future_image_prediction}
\end{equation}
We start with $\tilde s_{t+1}=s_{t+1}$. At each subsequent step, we set $\tilde s_k=\hat s_k$ and compute the actor's mean action from the preceding prediction. We resize each predicted frame to $84\times84$ pixels to maintain the same input format as for observed states.

Repeating this operation $H$ times gives the sequence
\begin{equation}
 \mathcal S_t^{\mathrm{pred}}=
 (\hat s_{t+2},\hat s_{t+3},\ldots,\hat s_{t+H+1})
 \label{eq:predicted_image_sequence}
\end{equation}
The prediction horizon $H$ counts only newly generated frames. It excludes the starting observation $s_{t+1}$. For example, with $H=2$ we generate frames at $t+2$ and $t+3$.

\subsection{A learning target that incorporates the values of predicted states}
\label{sec:value_learning_with_predicted_images}

We use the version of predictive value learning~\cite{kato2025} that weights all predicted time steps equally. The value of the observed next state and the mean value of the $H$ predicted states each receive a weight of $1/2$. This extends Eq.~(\ref{eq:target_value}) to
\begin{equation}
 y_t^{\mathrm{pred}}=r_t+\gamma c_t\left[
 \frac{1}{2}\bar V(s_{t+1})+
 \frac{1}{2H}\sum_{k=1}^{H}\bar V(\hat s_{t+k+1})\right]
 \label{eq:pred_target}
\end{equation}
We compute each state value using Eq.~(\ref{eq:soft_value}). We use the actor's mean action to predict images and sample an action from the policy at each state to estimate its value.

The only reward in Eq.~(\ref{eq:pred_target}) is the observed reward $r_t$. The target includes no sum of predicted future rewards. Increasing $H$ extends the time span over which we average the values while keeping the total weight of the predicted sequence fixed. The continuation flag $c_t$ applies to the entire value term in brackets.

Replacing $y_t$ in Eq.~(\ref{eq:sac_loss}) with $y_t^{\mathrm{pred}}$ gives the predictive value loss
\begin{equation}
 \mathcal L_{\mathrm{Pred}}=
 \mathbb E_{\mathcal D}\left[\sum_{i=1}^{2}
 \bigl(Q_{\theta_i}(s_t,a_t)-y_t^{\mathrm{pred}}\bigr)^2\right]
 \label{eq:pred_loss}
\end{equation}
We stop gradients through image prediction and target computation. This loss specifies a target for the $Q$-value but leaves the choice of image regions used to estimate it unconstrained.

\section{Saliency guidance for observed and predicted images}
\label{sec:method}
\subsection{Overview of the method}

We apply saliency guidance to the current observation, the observed next state, and the $H$ predicted states in the sequence
\begin{equation}
 \mathcal X_t=(s_t,s_{t+1},\hat s_{t+2},\ldots,\hat s_{t+H+1})
 \label{eq:saliency_input_sequence}
\end{equation}

\begin{figure}[!htb]
\centering
\FIG{\includegraphics[width=\linewidth]{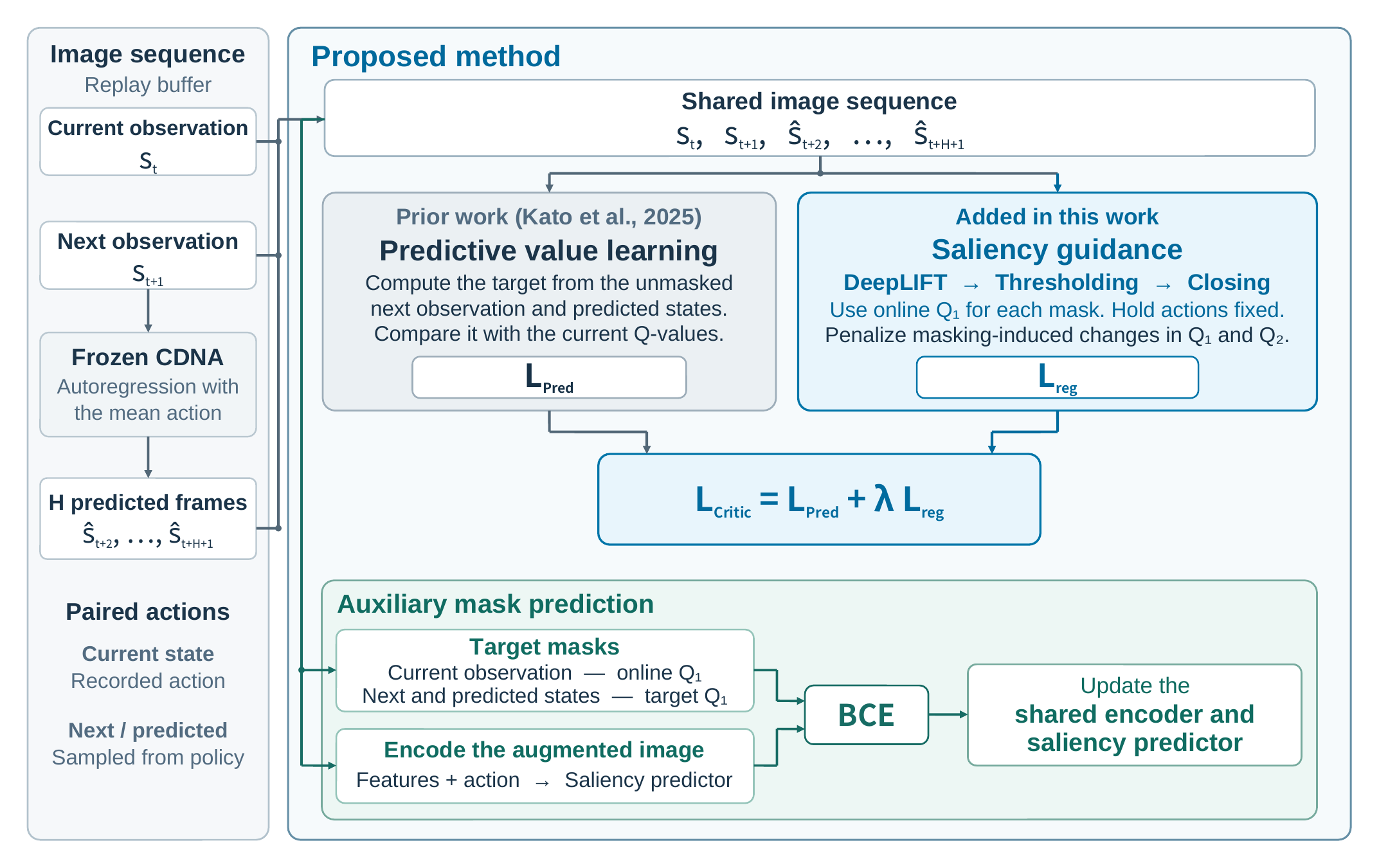}}
{\caption{Saliency guidance in predictive value learning. Both branches use the image sequence on the left. The upper branch updates the critic using the predictive value loss and the mask regularization loss. The lower branch updates the shared encoder and the saliency predictor by minimizing the binary cross-entropy (BCE) between predicted and target masks.}
\label{fig:propose_flow2}}
\end{figure}

In the upper branch of Figure~\ref{fig:propose_flow2}, we compute the predictive value loss in Eq.~(\ref{eq:pred_loss}) from the original images and add a regularization term. For each input, we hold its associated action fixed and measure how much the $Q$-value changes when we replace pixels outside regions with high attribution scores. The regularizer places no constraint on how $Q$-values vary across time steps.

The lower branch uses the same encoder in an auxiliary task that predicts saliency masks from images and actions. After training, the actor alone selects actions. Action selection requires neither image prediction nor attribution computation.

\subsection{Pixel attribution with DeepLIFT}
\label{sec:attribution_based_saliency_estimation}

Let $x$ denote an input in the sequence $\mathcal X_t$ and $a$ its associated action. To examine how local structures such as edges contribute to the $Q$-value estimate, we use a Gaussian-blurred version of $x$ as the reference input for DeepLIFT~\cite{shrikumarLearningImportantFeatures2017}.
\begin{equation}
 x^{\mathrm{ref}}=G_{\sigma,K}(x)
 \label{eq:deeplift_reference}
\end{equation}
The Gaussian filter $G_{\sigma,K}$ has standard deviation $\sigma=5$ and kernel size $K\times K=21\times21$. We filter each channel separately and use reflection padding at the boundaries.

Let $Q^{\mathrm{attr}}$ denote the $Q$-network used to generate a mask. Holding $a$ fixed, we compute the contribution of each input element to the change in $Q$-value from the reference input $x^{\mathrm{ref}}$ to the original input $x$.
\begin{equation}
 A(x,a)=\operatorname{DeepLIFT}\bigl(Q^{\mathrm{attr}}(\cdot,a),x,x^{\mathrm{ref}}\bigr)
 \label{eq:deeplift_attribution}
\end{equation}
For the regularization masks, we use the first online critic network $Q_{\theta_1}$ at every time step. For the target masks in the auxiliary task, the choice of network depends on the time step, as described in Section~\ref{sec:aux}. Neither type of mask incorporates attributions from the second network. We use Captum's DeepLIFT implementation with our own code for propagating attributions through LayerNorm.

Let $f$ index the frames in the input, $u$ a pixel location, and $c$ a color channel. To obtain the attribution score $D_f(u)$ at location $u$, we sum the signed attributions across the RGB channels and then take the absolute value.
\begin{equation}
 D_f(u)=\left|\sum_{c\in\{R,G,B\}} A_{f,c}(x,a)[u]\right|
 \label{eq:attribution_map}
\end{equation}
Positive and negative contributions from different channels can therefore cancel. We compute one attribution map per frame, without aggregating across the three frames.

\subsection{Generating and refining saliency masks}
\label{sec:spatial_mask_refinement}

We compute a threshold $\tau_f$ from a quantile of the attribution scores over all pixels in frame $f$. The initial mask is
\begin{equation}
 M_{0,f}(u)=\mathbf{1}\bigl\{D_f(u)\geq\tau_f\bigr\}
 \label{eq:initial_saliency_mask}
\end{equation}
The indicator $\mathbf{1}$ equals one when the condition holds and zero otherwise. We use the 98th percentile for Cartpole Balance and Cartpole Swingup and the 95th percentile for Finger Spin. We apply no min--max normalization before thresholding. We retain pixels whose scores equal the threshold, so the fraction of pixels retained also depends on the number of ties.

To fill small holes and gaps left by thresholding, we apply morphological closing~\cite{gonzalezDigitalImageProcessing2018} with a square $5\times5$-pixel structuring element $B$. This consists of one dilation $\oplus$ followed by one erosion $\ominus$.
\begin{equation}
 M_f=(M_{0,f}\oplus B)\ominus B
 \label{eq:mask_generation}
\end{equation}
We use geodesic boundary handling for closing. The refined mask can include pixels that originally had low attribution scores.

We apply the same mask to all three RGB channels of a given frame. Let $M(x,a)$ denote the stack of masks for all frames and $\odot$ elementwise multiplication. The masked input for regularization is
\begin{equation}
 x^{\mathrm{mask}}=x\odot M(x,a)+z\bigl(1-M(x,a)\bigr)
 \label{eq:masked_image}
\end{equation}
At each time step, we draw a single scalar $z$ uniformly between the minimum and maximum values of the entire image tensor in the minibatch. At that time step, we replace every pixel outside the mask with this same value across all samples, frames, and channels. We replace pixels on the 0--255 scale before the encoder divides the input by 255.

\subsection{Regularizing $Q$-values before and after masking}
\label{sec:saliency_guided_value_learning}

We pair the current observation $s_t$ with the action $a_t$ stored in the replay buffer. For the next observation and the predicted states, we reuse the actions sampled to compute the values in Eq.~(\ref{eq:soft_value}). We denote these actions by
\begin{equation}
 \begin{aligned}
 a_{t+1}^{\mathrm{reg}} &\sim\pi(\cdot\mid s_{t+1}),\\
 a_{t+k+1}^{\mathrm{reg}} &\sim\pi(\cdot\mid\hat s_{t+k+1}),\quad k=1,\ldots,H
 \end{aligned}
 \label{eq:regularization_actions}
\end{equation}
For each input, the action stays fixed from attribution computation through the comparison of $Q$-values before and after masking.

SGQN~\cite{bertoinLookWhereYou2022} regularizes $Q$-values for observed images. We extend this regularization to predicted images. We generate the mask using the first online $Q$-network and sum the squared differences across both online networks to obtain the error
\begin{equation}
 e(x,a)=\sum_{i=1}^{2}
 \bigl[Q_{\theta_i}(x,a)-Q_{\theta_i}(x^{\mathrm{mask}},a)\bigr]^2
 \label{eq:mask_error}
\end{equation}
Gradients from both the masked and unmasked $Q$-values propagate to the critic. We hold the generated mask fixed, so gradients from the regularization loss do not propagate through attribution computation, thresholding, or closing. They also do not propagate through image prediction.

For a single transition, we combine these errors in a weighted sum,
\begin{equation}
 \begin{aligned}
 \ell_{\mathrm{reg},t}={}&\frac12e(s_t,a_t)
 +\frac14e(s_{t+1},a_{t+1}^{\mathrm{reg}})\\
 &+\frac{1}{4H}\sum_{k=1}^{H}
 e(\hat s_{t+k+1},a_{t+k+1}^{\mathrm{reg}}).
 \end{aligned}
 \label{eq:sample_reg_loss}
\end{equation}
The current observation receives a weight of $1/2$, the observed next state $1/4$, and the predicted sequence a total of $1/4$. The total weight of the predictions stays fixed as $H$ increases. We regularize the transitions selected according to Section~\ref{sec:pixel_space_future_prediction} and omit the continuation flag $c_t$ from Eq.~(\ref{eq:sample_reg_loss}).

We define the mask regularization loss as the expected value of $\ell_{\mathrm{reg},t}$ over transitions, sampled actions, and replacement values.
\begin{equation}
 \mathcal L_{\mathrm{reg}}=\mathbb E[\ell_{\mathrm{reg},t}]
 \label{eq:reg_loss}
\end{equation}
We estimate this expectation by averaging over a minibatch. The critic objective combines the mask regularization loss with the predictive value loss in Eq.~(\ref{eq:pred_loss}).
\begin{equation}
 \mathcal L_{\mathrm{Critic}}=\mathcal L_{\mathrm{Pred}}+
 \lambda\mathcal L_{\mathrm{reg}}
 \label{eq:total_loss}
\end{equation}
We set $\lambda=0.5$. At every training step, we generate masks for regularization and update both $Q$-networks and the critic's encoder. This update affects the convolutional layers shared with the actor but leaves the actor's own output layers unchanged.

\subsection{Auxiliary learning for saliency mask prediction}
\label{sec:aux}

We use mask prediction as an auxiliary task to train the shared encoder to represent regions that contribute to value estimation. The task covers all inputs in Eq.~(\ref{eq:saliency_input_sequence}). We generate target masks using the first online network $Q_{\theta_1}$ for the current observation and the first target network $\bar Q_1$ for the next observation and the predicted states. We follow Eqs.~(\ref{eq:deeplift_reference})--(\ref{eq:mask_generation}) in each case.

The shared encoder extracts features from an augmented image. The saliency predictor takes these features and the corresponding action as inputs. Every two training steps, we update the predictor and shared encoder to minimize the binary cross-entropy (BCE) between the predicted mask and the target mask. We perform this update separately from the critic update in Eq.~(\ref{eq:total_loss}). We always compute the regularization masks directly from attributions to the $Q$-value, independently of the saliency predictor's output.

\section{Experiments}
\label{sec:experiments}
\subsection{Experimental setup}
\label{sec:experimental_setup}

\begin{figure}[!htb]
\centering
\FIG{\includegraphics[width=0.77\linewidth]{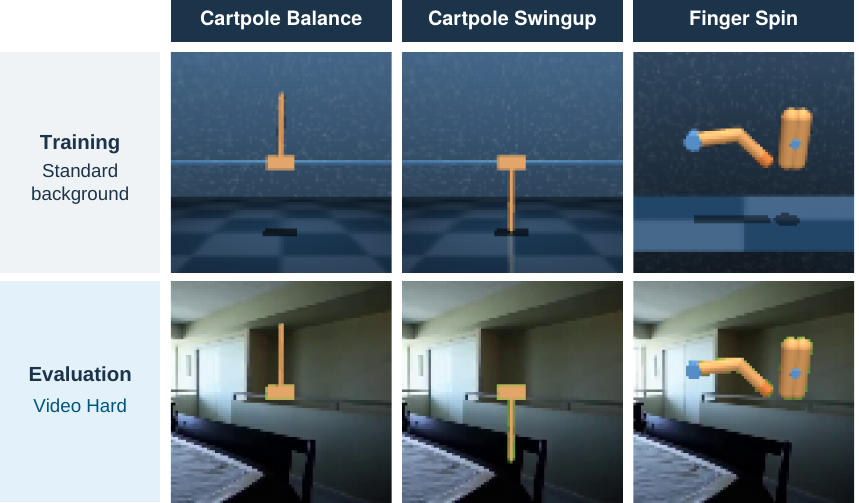}}
{\caption{Training and evaluation environments. For each task, the top row shows the standard training background. The bottom row shows an example of the Video Hard evaluation condition, in which video replaces the sky and floor.}
\label{fig:task_environments}}
\end{figure}

We trained policies with standard backgrounds and measured their returns with video backgrounds. Figure~\ref{fig:task_environments} shows the three tasks. In Cartpole Balance, the agent moves the cart to keep the pole upright. In Cartpole Swingup, it first swings the pole up from a downward position and then keeps it upright. In Finger Spin, the agent repeatedly brings a mechanical finger into contact with a spinner to keep it rotating.

We used the 100 Video Hard clips derived from RealEstate10K in the \href{https://github.com/nicklashansen/dmcontrol-generalization-benchmark\#datasets}{public dataset} of the DMControl Generalization Benchmark (DMControl-GB)~\cite{hansenGeneralizationReinforcementLearning2021}. We selected the clips in sequence, one per episode. None of the evaluation clips were used to pretrain CDNA. We used dm\_control 0.0.301472480 and MuJoCo 2.0.

Our baseline was SGQN~\cite{bertoinLookWhereYou2022}, which applies saliency guidance to observed images. We tested prediction horizons of $H=2,4,9$ for our method. In each of Eqs.~(\ref{eq:pred_target}) and~(\ref{eq:sample_reg_loss}), we distributed the weight assigned to the predicted sequence equally across its time steps. On Cartpole Balance, we also fixed $H=2$ and compared predictive value learning with and without saliency guidance.

\begin{table}[!htb]
\centering
\caption{Experimental settings. Task-specific values are listed in the order Cartpole Balance, Cartpole Swingup, and Finger Spin.}
\label{tab:experimental_setup}
\small
\renewcommand{\arraystretch}{1.00}
\vspace{4bp}
\begin{tabular}{@{}>{\RaggedRight\arraybackslash}p{0.37\linewidth}@{\hspace{0.025\linewidth}}>{\RaggedRight\arraybackslash}p{0.605\linewidth}@{}}
\toprule
\textbf{Parameter} & \textbf{Setting} \\
\midrule
Image input & Three consecutive $84\times84$ RGB frames \\
Action repeat & 4 / 8 / 2 \\
Training steps & $50{,}000$ (random exploration for the first $1{,}000$) \\
Evaluation interval and policy & Every $5{,}000$ steps, using the mean action \\
Evaluation episodes & 30 per run at each evaluation point \\
Training seeds & 10081, 10082, 10083 (one run each) \\
\midrule
Base algorithm and optimizer & SAC+AE, Adam \\
Learning rate and discount & $10^{-3}$ for both actor and critic, $\gamma=0.99$ \\
Minibatch and buffer capacity & 128 transitions, total training steps $+1$ \\
Encoder & 11 convolutional layers (32 filters each), 100-D output \\
Actor and each $Q$-network & Two hidden layers of $1{,}024$ units each \\
Update intervals & Critic every step, actor and target networks every 2 steps \\
Target update coefficients & 0.01 for $Q$-networks, 0.05 for the encoder \\
\midrule
Image predictor & Frozen CDNA, six frames of history \\
Prediction horizon & $H=2,4,9$ \\
Attribution method & Captum DeepLIFT with custom LayerNorm attribution \\
Reference and aggregation & Gaussian blur ($K=21$, $\sigma=5$), $\lvert A_R+A_G+A_B\rvert$ \\
Threshold & 98th / 98th / 95th percentile \\
Mask refinement & One $5\times5$ closing operation, geodesic boundaries \\
Regularization and auxiliary task & $\lambda=0.5$, mask prediction every 2 steps \\
\bottomrule
\end{tabular}
\end{table}

Each training step in Table~\ref{tab:experimental_setup} corresponds to one action selection. We sum the rewards over the repetitions of that action. An episode ends when the environment reaches a terminal state or the simulator completes $1{,}000$ steps. The episode limits are thus 250, 125, and 500 action selections in the order shown in the table. We compare methods within tasks because the number of simulator steps per training step varies by task.

For every condition, we used the same three training seeds, with one run per seed. We evaluated each policy at 11 points from the start of training through $50{,}000$ steps. At each point, we used the policy's mean action and averaged the undiscounted returns over 30 episodes for each run. Let $R_1,R_2,R_3$ denote the three run averages and $\bar R$ their mean. We report $\bar R$ and the standard deviation $\sqrt{\sum_{j=1}^{3}(R_j-\bar R)^2/3}$.

\FloatBarrier
\Needspace{7\baselineskip}
\subsection{Control performance under dynamic backgrounds}
\label{sec:performance_distractions}

\begin{figure}[!htb]
\centering
\FIG{\includegraphics[width=\linewidth]{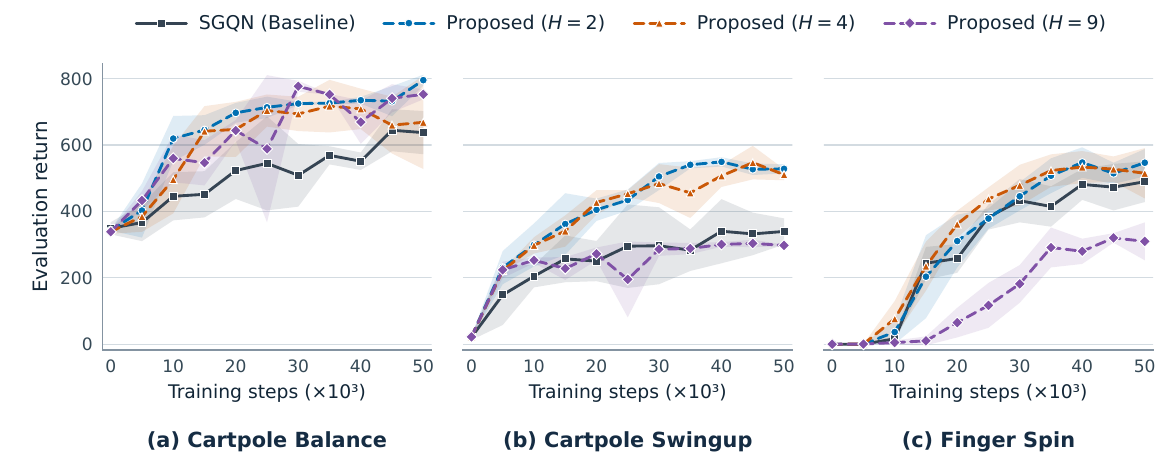}}
{\caption{Evaluation returns under Video Hard as a function of training steps (in thousands). Solid lines show SGQN and dashed lines show our method. Colors and markers on the dashed lines indicate the prediction horizon $H$. Points show the mean over three runs and bands span $\pm$ one standard deviation.}
\label{fig:learning_curves}}
\end{figure}

Figure~\ref{fig:learning_curves} shows evaluation returns over the course of training. On Cartpole Balance and Cartpole Swingup, mean returns for $H=2$ and $H=4$ exceeded those of SGQN at every evaluation from $5{,}000$ steps onward. On Finger Spin, mean returns for both horizons were lower than for SGQN at $15{,}000$ steps. At $25{,}000$ steps, the mean for $H=2$ was below that of SGQN and the mean for $H=4$ was above it. From $30{,}000$ steps onward, both means exceeded that of SGQN.

\begin{table}[!htb]
\centering
\caption{Evaluation returns under Video Hard at $50{,}000$ steps. Entries show the mean $\pm$ one standard deviation across three runs. Boldface marks the highest mean for each task.}
\label{tab:video_hard_returns}
\small
\setlength{\tabcolsep}{1pt}
\renewcommand{\arraystretch}{1.22}
\vspace{4bp}
\begin{tabular*}{\linewidth}{@{\extracolsep{\fill}}lccc@{}}
\toprule
\textbf{Method} & \shortstack{\textbf{Cartpole}\\\textbf{Balance}} &
\shortstack{\textbf{Cartpole}\\\textbf{Swingup}} & \textbf{Finger Spin}\\
\midrule
SGQN & $637.5 \pm 65.0$ & $339.8 \pm 39.4$ & $489.6 \pm 61.3$ \\
Proposed ($H=2$) & $\mathbf{795.6}\pm16.3$ & $\mathbf{528.4}\pm13.8$ & $\mathbf{546.9}\pm41.2$ \\
Proposed ($H=4$) & $668.6 \pm 140.7$ & $510.9 \pm 16.8$ & $515.0 \pm 75.8$ \\
Proposed ($H=9$) & $752.9 \pm 14.9$ & $297.8 \pm 2.6$ & $309.9 \pm 57.0$ \\
\bottomrule
\end{tabular*}
\end{table}

At the final evaluation (Table~\ref{tab:video_hard_returns}), mean returns were highest with $H=2$ on all three tasks. With $H=4$, mean returns also exceeded those of SGQN on all three tasks. With $H=9$, the mean exceeded that of SGQN only on Cartpole Balance.

SGQN and our method differ in whether they predict future images, how they generate masks, and the time steps at which they apply saliency guidance. Because both methods use saliency guidance, this comparison cannot isolate its contribution to predictive value learning.

\FloatBarrier
\Needspace{10\baselineskip}
\subsection{Saliency guidance at a fixed prediction horizon}
\label{sec:effect_saliency_guidance}

Table~\ref{tab:saliency_ablation} compares predictive value learning without saliency guidance (A) and with it (E) on Cartpole Balance at a fixed horizon of two frames. Both conditions generated $\hat s_{t+2}$ and $\hat s_{t+3}$ starting from the observed next state $s_{t+1}$. We matched the learning rates, the architecture of the shared components, the pretrained CDNA weights, preprocessing, seeds, number of training steps, and evaluation settings. Unlike the SGQN baseline in Table~\ref{tab:video_hard_returns}, condition A uses predicted images.

\begin{table}[!htb]
\centering
\caption{Cartpole Balance with two predicted frames. Evaluation returns under Video Hard at $50{,}000$ steps are reported as the mean $\pm$ one standard deviation across three runs per condition.}
\label{tab:saliency_ablation}
\small
\setlength{\tabcolsep}{1pt}
\renewcommand{\arraystretch}{1.18}
\vspace{4bp}
\begin{tabular*}{\linewidth}{@{\extracolsep{\fill}}lccc@{}}
\toprule
\textbf{Condition} & \textbf{Mask regularization} & \textbf{Auxiliary BCE loss} & \textbf{Evaluation return} \\
\midrule
A (prediction only) & No & No & $226.7\pm44.4$ \\
E (proposed) & Yes & Yes & $795.6\pm16.3$ \\
\bottomrule
\end{tabular*}
\end{table}
\FloatBarrier

The mean evaluation return was 795.6 with saliency guidance (E) and 226.7 without it (A). Condition E reuses the three Cartpole Balance runs reported for $H=2$ in Table~\ref{tab:video_hard_returns}. Because we added regularization on observed and predicted images together with the auxiliary BCE loss, this comparison cannot isolate the contribution of regularizing predicted images alone.

\FloatBarrier
\subsection{Prediction horizon and final evaluation return}
\label{sec:prediction_horizon}

\begin{figure}[!htb]
\centering
\FIG{\includegraphics[width=0.84\linewidth]{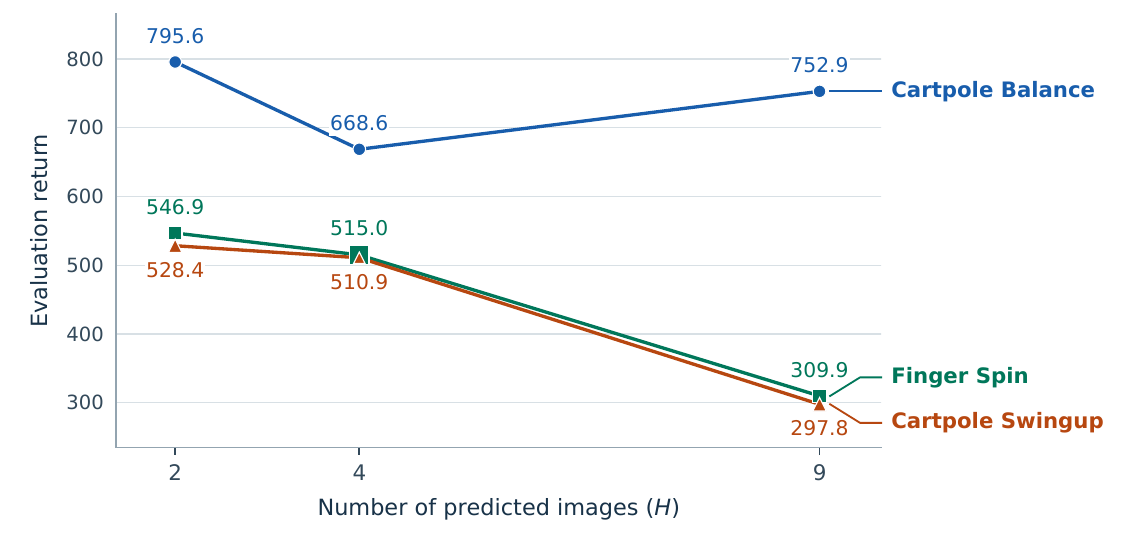}}
{\caption{Final evaluation returns by prediction horizon $H$. Each point is the mean across three runs and corresponds to the endpoint of a dashed curve in Figure~\ref{fig:learning_curves}. Colors and markers identify tasks. Solid lines connect points for the same task.}
\label{fig:prediction_horizon}}
\end{figure}

At $50{,}000$ steps, mean returns were lower at $H=4$ than at $H=2$ on all three tasks (Figure~\ref{fig:prediction_horizon}). The difference between $H=4$ and $H=9$ varied by task. On Cartpole Swingup, the mean fell from 510.9 to 297.8, and on Finger Spin, it fell from 515.0 to 309.9. On Cartpole Balance, the mean rose from 668.6 to 752.9. The standard deviation on this task was larger at $H=4$ (140.7) than at $H=2$ or $H=9$, making it difficult to infer a consistent trend from the means alone.

\Needspace{5\baselineskip}
The total weight of the predicted sequence is fixed at $1/2$ inside the brackets in Eq.~(\ref{eq:pred_target}) and at $1/4$ in Eq.~(\ref{eq:sample_reg_loss}). For example, as $H$ increases from 2 to 9, the weight of each prediction in the learning target falls from $1/4$ to $1/18$ before multiplication by $\gamma c_t$. A longer horizon therefore adds information from later time steps while reducing the relative weight of nearer predictions. Errors can also accumulate during autoregressive prediction. The returns alone cannot distinguish the contributions of these factors to the observed differences in performance.

\FloatBarrier
\Needspace{10\baselineskip}
\subsection{Comparing predicted images before and after masking}
\label{sec:qualitative_analysis}

When part of the controlled object is missing from a masked image, the predictor may have lost its outline or the mask may have removed it. For each task, Figure~\ref{fig:prediction_masks} shows the next observation followed by four predicted frames in chronological order. Within each column, we held the image, action, and $Q$-network fixed and varied only the method used to generate the mask. For visualization, pixels outside the mask appear in black.

\begin{figure}[!htb]
\centering
\FIG{\includegraphics[width=0.77\linewidth]{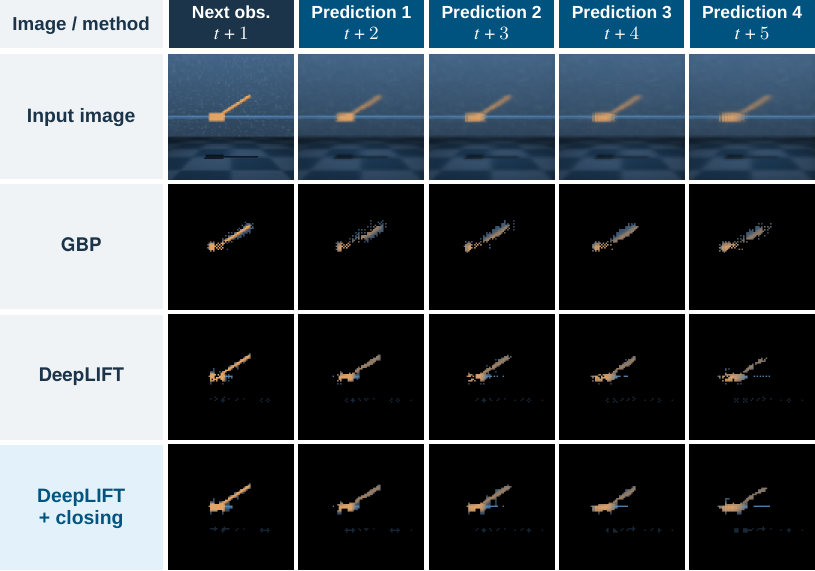}}
{\caption{(a) Cartpole Balance. The top row shows the next observation followed by four predicted frames. The three rows below show the same images after masking. The outline of the pole blurs in the predictions, and some background near the cart remains visible even after mask refinement.}
\label{fig:prediction_masks}}
\end{figure}

On Cartpole Balance (Figure~\ref{fig:prediction_masks}a), the outline of the pole is already less distinct in the first prediction than in the next observation. In that column, the GBP mask leaves gaps along the pole, whereas the refined DeepLIFT mask retains a continuous region from the cart along the pole. On Cartpole Swingup (Figure~\ref{fig:prediction_masks_swingup}b), the selected region changes orientation as the pole tilts. After closing, the mask also retains some of the background around the cart.

\begin{figure}[!htbp]
\ContinuedFloat
\centering
\FIG{\includegraphics[width=0.77\linewidth]{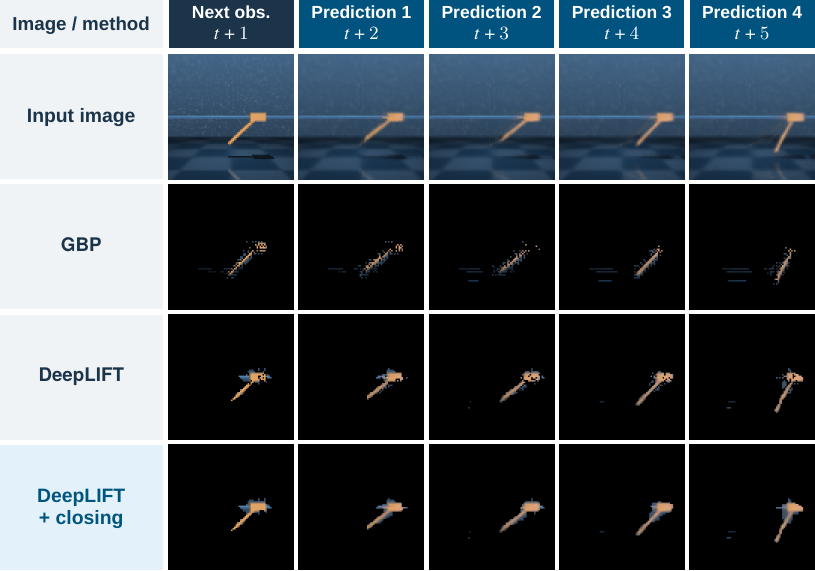}}
{\caption{(b) Cartpole Swingup. From left to right, the columns show the next observation and four successive predictions. Comparing the rows within a column shows which parts of the cart and pole each mask retains.}
\label{fig:prediction_masks_swingup}}
\end{figure}

\begin{figure}[!htbp]
\ContinuedFloat
\centering
\FIG{\includegraphics[width=0.77\linewidth]{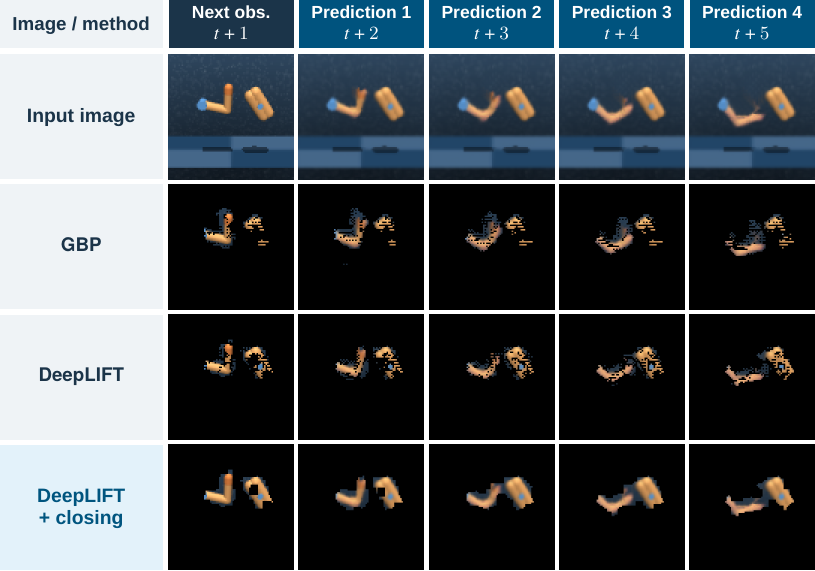}}
{\caption{(c) Finger Spin. The fingertip is already blurred in the first predicted frame before masking. The lower three rows of that column show how gaps in the finger and spinner vary with the mask generation method.}
\label{fig:prediction_masks_finger}}
\end{figure}
\FloatBarrier
On Finger Spin (Figure~\ref{fig:prediction_masks_finger}c), the fingertip is indistinct in the first prediction even before masking. In that column, DeepLIFT retains a more continuous region along the finger than GBP. Closing also reduces the gaps inside the spinner. As the bottom row of Figure~\ref{fig:saliency_mask_gbp_dpl3} illustrates, however, closing can also retain parts of the surrounding background.

Closing can fill local gaps in a binary mask, but it cannot recover contours lost during image prediction. The columns of Figure~\ref{fig:prediction_masks} represent time steps within a single sequence for each task. They neither compare policies trained with different values of $H$ nor show predictions as far as the ninth frame. These examples alone cannot explain the differences in return in Figure~\ref{fig:prediction_horizon}.

\FloatBarrier
\subsection{Discussion and scope}
\label{sec:discussion}

We compared methods on three tasks with video backgrounds. We did not measure the difference in returns between standard and video backgrounds. We therefore cannot determine whether our method mitigates any drop in performance when the background changes. The comparisons are based on the means and standard deviations of three runs per condition. We compared predictive value learning with and without saliency guidance at a fixed horizon only on Cartpole Balance with two predicted frames.

To isolate the contribution of $Q$-value regularization on predicted images, we would need to compare training with and without the term for the predicted sequence in Eq.~(\ref{eq:sample_reg_loss}), holding the predictive value loss and the auxiliary task fixed. Separate comparisons could assess the contributions of DeepLIFT and closing by varying the attribution method and testing masks with and without refinement.

For each training transition, the method predicts $H$ frames sequentially and computes regularization masks at $H+2$ time steps. The computational cost therefore grows with the horizon. We matched the number of policy training steps across methods. We did not evaluate efficiency in terms of total data use or runtime, including CDNA pretraining.

\section{Conclusion}
\label{Conclusion}

We extended predictive value learning by applying saliency guidance to both observed images and future frames predicted in pixel space. To generate regularization masks for both types of input, we compute pixel attributions with DeepLIFT, threshold the scores, and refine the masks with morphological closing. We penalize changes in $Q$-values after masking and use mask prediction as an auxiliary task to train the shared encoder.

On all three tasks with video backgrounds, final mean evaluation returns exceeded those of SGQN when we predicted two or four frames. Among the three horizons tested, two frames yielded the highest mean on every task. With nine frames, mean returns fell below those of SGQN on Cartpole Swingup and Finger Spin. On Cartpole Balance with the horizon fixed at two frames, predictive value learning with saliency guidance yielded a higher mean return than predictive value learning alone.

In future work, we will separate the contributions of regularization on observed and predicted images. At each predicted time step, we will also measure image prediction error and the change in $Q$-value after masking to investigate how the usefulness of longer horizons varies across tasks.

\ifdefined\Needspace\Needspace{28\baselineskip}\fi
\section*{Author Contributions}

\noindent\textbf{Yoshiki Kato}\enspace Conceptualization, Formal analysis, Investigation, Methodology, Software, Writing -- original draft\par
\noindent\textbf{Koma Torii}\enspace Formal analysis, Software, Validation, Visualization, Writing -- review \& editing\par
\noindent\textbf{Yuji Yamauchi}\enspace Conceptualization, Project administration, Supervision, Writing -- review \& editing\par

\section*{Funding}

\noindent This research did not receive external funding from any agencies.

\section*{Ethical Statement}

\noindent Not applicable.

\section*{Data Availability Statement}

\noindent The data supporting the findings of this study are available from the corresponding author upon reasonable request.

\section*{Conflict of Interest}

\noindent  The authors declare no conflict of interest.

\section*{Acknowledgments}

\noindent The authors used ChatGPT and Codex (OpenAI) to assist with translation, language editing, and the preparation of figures. The authors reviewed the final manuscript and take full responsibility for its content.


\end{document}